\documentclass{article}
\usepackage[sglblindworkshop, final]{neurips_2026}

\usepackage[utf8]{inputenc}
\usepackage[T1]{fontenc}
\usepackage{booktabs}
\usepackage{graphicx}
\usepackage{amsmath,amssymb,amsfonts}
\usepackage{microtype}
\usepackage{enumitem}
\usepackage{url}
\usepackage{xcolor}
\usepackage{hyperref}
\hypersetup{colorlinks=true, linkcolor=black, citecolor=blue!50!black,
            urlcolor=blue!50!black}

\workshoptitle{AI for Science: Verification in the Age of AI Scientists}

\makeatletter
\renewcommand{\@trackname}{Accepted at the AI for Science workshop (NeurIPS 2026).}
\makeatother

\title{Your Research Loop Is Measuring Noise:\\ Accept Rules for Autonomous
Experimentation}

\author{%
  Brian Jalaian \\
  University of West Florida \\
  \texttt{bjalaian@uwf.edu} \\
  \And
  Venkat R. Dasari \\
  DEVCOM Army Research Laboratory \\
  \texttt{venkateswara.r.dasari.civ@army.mil} \\
}

\begin{document}
\maketitle

\begin{abstract}
Autonomous research loops now run unattended: an agent proposes a change,
trains, compares against the incumbent, and keeps the change if the number
improved. Deployed loops such as Karpathy's \texttt{autoresearch} decide on a
\emph{single} run. Whether that is sound depends on one ratio, $\rho$, between
the effect the loop is hunting and the standard deviation of re-executing the
same code. We measure it for a published LLM distillation-and-quantization
pipeline, re-executing each of 16 conditions 30 times under a pinned
evaluation environment (480 runs, 7680 logged hyperparameter
trials). Before 4-bit quantization the replicate SD is
0.09--0.32 accuracy points; after it, the metric the
pipeline reports varies by 0.21--0.89. Quantizing the same trained model again varies about as much as a fresh re-execution does (pooled variance ratio 1.13, 95\% interval 0.87--1.48): the quantizer adds noise of its own. GPTQ's output depends on its calibration order, which the library's default shuffle redraws on every call. A fixed order makes each model's quantization reproducible but leaves an error that differs between models: the variance between models does not detectably change. The
optimizer effect the pipeline was built to find is not detected
($0.00\pm0.07$ points, inverse-variance pooled), so $\rho\le0.13$ for the pooled effect, and the
validation loss its search minimises does not track accuracy
($r=+0.08$, from \ensuremath{-}0.64 to +0.62 across
tasks). Replaying accept rules over the real runs, best-of-one keeps
45.8\% of exactly neutral candidates and peeking after every run
11.4\%, against a nominal 5\%. A Robbins normal-mixture
e-process that plugs in the incumbent's estimated mean is not anytime-valid; a
valid version on the information clock has 1.9\% power at a
half-SD effect against 18.0\% for a fixed five-run Welch test, and
needs $\sigma$: the smallest calibration budget tested without detectable inflation is
9 runs (8 on the post-quantization metric).
Finally, we examine a manuscript on which we are co-authors and whose full revision history we hold: its headline claim compares the maximum of five search
replicates with one baseline run, and holds on 3 of 8 tasks when the
same runs are summarised by their mean. The column that carries it entered the
paper at revision, in answer to a reviewer asking for better statistics.
\end{abstract}

\section{Introduction}

An autonomous research loop is a simple object: propose a change, evaluate,
compare against the incumbent, keep or discard, repeat. Systems of this shape
now write and run their own experiments at
scale~\citep{lu2024aiscientist,yamada2025aiscientistv2,chan2025mlebench,jiang2025aide,novikov2025alphaevolve}.
Their correctness rests entirely on the comparison step, which is performed by a
program that never gets suspicious. A human who sees a $0.3$-point gain
hesitates. A loop accepts it, commits it, and proposes the next change on top of
it.

The concrete case is worth stating precisely, because any reader can check it.
Karpathy's \texttt{autoresearch}~\citep{karpathy2026autoresearch} hands an
agent a real LLM training setup and lets it run overnight: ``it modifies the
code, trains for 5 minutes, checks if the result improved, keeps or discards,
and repeats.'' The metric is validation bits-per-byte, the budget is a fixed
five minutes of wall clock, and the agent's instruction file states the rule in
two lines: advance the branch if \texttt{val\_bpb} improved, \texttt{git
reset} if it did not, while treating differences of order $0.001$~bpb as
decision-relevant. The words \emph{seed}, \emph{variance}, \emph{noise} and
\emph{significance} appear nowhere in either document. This is not an oversight
peculiar to one repository; it is the default across the class, and it is a
defensible default \emph{if and only if} the effects being hunted are large
relative to the noise of re-execution. Write that ratio
\[
\rho \;=\; \frac{\text{typical true effect of a proposed change}}
                {\text{standard deviation of re-executing the same code}} .
\]
(For a seeded loop, read ``across seeds''.) When $\rho \gg 1$ the cheap rule is fine and statistics are a tax. When
$\rho \lesssim 1$ a single run cannot separate an improvement from luck: the
loop performs a random walk that ratchets on noise while its log shows a rising
curve. We are not aware of a published measurement of $\rho$, because measuring
it costs exactly the replicates
everyone skips.

We measure it for a published LLM pipeline, re-executed 30 times in each
of 16 conditions, and trace where the noise comes from.

\paragraph{Contributions.}
\begin{enumerate}[leftmargin=*,itemsep=1pt,topsep=2pt,parsep=0pt]
\item \textbf{A measured noise floor, and its source} ($\S$\ref{sec:floor}):
      480 re-executions and 7680 logged trials. Replicate SD is
      0.09--0.32 points before 4-bit quantization and
      0.21--0.89 after. Quantizing one trained model three more times reproduces most of the post-quantization spread; that re-quantization noise comes from the quantizer's unseeded calibration shuffle, while the variance between models is not detectably changed by a fixed order. Before quantization, in the four conditions tested, neither the search's draw nor GPU nondeterminism detectably dominates, except on HS/adam (singled out post hoc), where the search's draw dominates. The optimizer
      effect the pipeline was built to detect is not detected
      ($\rho\le0.13$ pooled, and $\rho\le1.2$ for every task).
\item \textbf{A proxy a loop cannot gate on} ($\S$\ref{sec:proxy}): validation
      loss does not track accuracy, and its sign differs by task.
\item \textbf{Accept rules replayed over the real runs} ($\S$\ref{sec:rules}):
      best-of-one accepts 45.8\% of identical candidates and peeking
      11.4\%; a plug-in e-process is not anytime-valid, and the valid one
      costs power (1.9\% against 18.0\% for Welch) and
      needs a calibrated $\sigma$ (no detectable inflation from 9 runs).
\item \textbf{A documented failure in the wild, with provenance}
      ($\S$\ref{sec:wild}): our own manuscript, whose complete revision history we hold, so the column carrying the claim can be traced to the revision that added it.
\end{enumerate}

\section{Positioning}

\paragraph{Variance in ML benchmarking is old news; accept rules are not.}
That single-run comparisons are unreliable has been shown repeatedly: in
language
modelling~\citep{melis2018stateoftheart,reimers2017scoredistributions,dodge2019showyourwork},
GANs~\citep{lucic2018gansequal}, reinforcement
learning~\citep{henderson2018deeprl,agarwal2021precipice} and benchmark
pipelines generally~\citep{bouthillier2021variance}; the field has been warned
about the resulting winner's curse for years~\citep{sculley2018winnerscurse},
and the argument now extends to LLM
evaluation~\citep{miller2024errorbars,biderman2024trenches}. That literature
addresses a human author: report distributions, not maxima. A loop cannot act on
advice. It needs a \emph{decision rule} with a stated error guarantee, and that
guarantee needs a number ($\sigma$) we could not find published for a modern
compression pipeline. Supplying it, and the rule that consumes it, is what this
paper does.

\paragraph{Two axes of unreliability.}
\citet{ning2026onerun} show concurrently that an \emph{idea} admits many
plausible implementations, so scoring one and crediting the idea is an
``implementation lottery'' whose winner flips in a quarter to nearly half of
decisions. Their axis is which implementation was sampled; ours is re-execution of
one fixed implementation, which they treat as a small baseline. Here it reaches
0.9 points on the reported metric, most of it added by quantization rather than by the search. If the two are
independent they add. And where their remedy is an audit after the fact, a loop
needs a rule that runs inside it.

\paragraph{Accept rules and sequential testing.}
An early margin rule is the Ladder of \citet{blum2015ladder},
which updates a leaderboard only when an improvement exceeds a noise threshold.
The nearest existing accept rule in machine learning is
AdaStop~\citep{mathieu2024adastop}, a group-sequential test that adapts how many
executions are needed to compare deep RL agents. Group-sequential designs, like
the sequential probability ratio test they descend
from~\citep{wald1945sequential}, fix a schedule of looks in advance, whereas an
autonomous loop decides when to stop on its own. We therefore study an e-process,
valid at \emph{every} stopping time by Ville's
inequality~\citep{ville1939collectif} applied to Robbins' normal
mixture~\citep{robbins1970lil}, in the modern form developed by
\citet{howard2021confseq}, \citet{vovk2021evalues}, \citet{ramdas2023savi} and
\citet{grunwald2024safetesting}, and we measure both what a loop pays for
peeking without that guarantee and what the guarantee costs in power. \citet{sargsyan2025rigor} enforces an error budget over
a stream of AI-generated discoveries with online false discovery rate
control~\citep{benjamini1995fdr}: that controls the stream while we control the
individual decision, and the two compose. \citet{hsu2026sequentialeval} apply
confidence sequences to evaluating a \emph{static} model on a fixed question
set: precedent for the machinery, but a different decision, since our
alternative hypothesis is a code change rather than a model. Outside ML, loops
that propose or run physical experiments face the same
question~\citep{boiko2023coscientist,gottweis2026coscientist}, and there it has
already gone wrong in public: the A-Lab autonomous materials
laboratory~\citep{szymanski2023alab} required an author
correction~\citep{szymanski2026alabcorrection} after re-analysis found 4 of 40
automatically accepted syntheses inconclusive.

\section{Setup}
\label{sec:setup}

\paragraph{The pipeline.}
Task-specific training data (about 600 instructions per task) were synthesised once in
a Self-Instruct style~\citep{wang2023selfinstruct} by the original study, whose
manifests record Llama~4 Scout~\citep{meta2025llama4} as the generator; a vocabulary-aligned 70B
teacher (Llama~3.3-70B-Instruct~\citep{grattafiori2024llama3}) supplies logits for KL
distillation~\citep{hinton2015distilling} into a Llama~3.2-3B student under
LoRA~\citep{hu2021lora}; a 16-trial Optuna
Tree-structured Parzen Estimator (TPE)
search~\citep{bergstra2011tpe,akiba2019optuna} selects the distillation weight
$\lambda$, LoRA rank and scale, learning rate, temperature and weight decay
\emph{by validation loss} (ranges in Appendix~\ref{app:floor}); the merged student
is quantized to 4-bit weights with GPTQ~\citep{frantar2023gptq} through
\texttt{llmcompressor}~0.7.1~\citep{llmcompressor}, whose default draws the order of
its calibration rows at random on every call; and the result
is evaluated on its task's benchmark (one of 8~\citep{clark2018arc,talmor2019commonsenseqa,zellers2019hellaswag,hendrycks2021mmlu,mihaylov2018openbookqa,bisk2020piqa,sap2019socialiqa,sakaguchi2020winogrande}) with
\texttt{lm-eval-harness}~\citep{gao2024evalharness}. The comparison the
pipeline exists to make is Adam~\citep{kingma2015adam} against
Muon~\citep{jordan2024muon}, testing whether the pretraining-era observation
that an outlier-safe recipe built around Muon quantizes more
gracefully~\citep{park2025outliersafe} extends to fine-tuning.

\paragraph{The replication.}
We re-executed this pipeline in each of 16 conditions (8 tasks
$\times$ two optimizers) to $n=30$ replicates: 480 runs,
960 benchmark evaluations and 7680 hyperparameter trials, every
run completing and every trial logged. Every run carries a matched pre- and
post-quantization evaluation on NVIDIA B200 GPUs under one pinned harness (\texttt{lm-eval}~0.4.9.1
under vLLM~\citep{kwon2023vllm}, identical \texttt{model\_args}), and every run
used the same code, data, search space and budget. The pipeline does not seed
its search, so replicates differ in the Optuna draw, in nondeterministic GPU
kernels during training, and in the quantizer's random calibration order (data
split, data order and the Trainer's seed are fixed). That is the
point: it is precisely how a loop re-runs a proposal it has already written. The data-synthesis stage was not
re-executed; one frozen synthetic dataset is shared by all 480 runs, so
the $\sigma$ we report is that of training, quantization and evaluation with the
data held fixed.

\section{The noise floor}
\label{sec:floor}

\begin{figure}[t]
\centering
\includegraphics[width=0.86\linewidth]{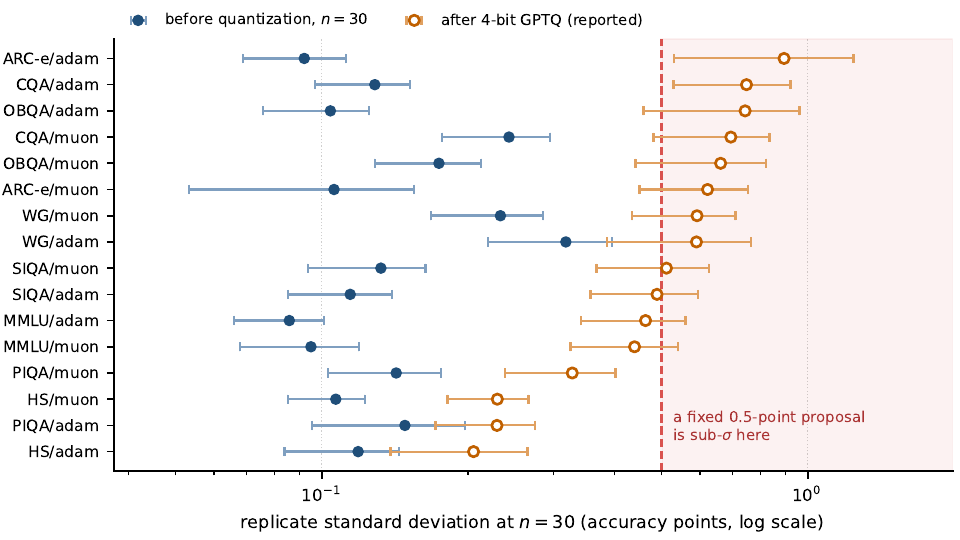}
\caption{\textbf{Quantization, not training, sets the noise floor.}
Per-condition replicate standard deviation at $n=30$ (log axis) with
10k-bootstrap 95\% CIs, before (filled) and after (hollow) 4-bit GPTQ
quantization. The dashed line is the fixed $0.5$-point improvement used
throughout the paper; in the shaded region the replicate SD exceeds it, so a
single run cannot separate it from luck. Before quantization no condition is
there; after it, 9 of 16 are. Values are tabulated in
Appendix~\ref{app:floor}.}
\label{fig:floor}
\end{figure}

Figure~\ref{fig:floor} is the central measurement, and four things follow.

\paragraph{The reported metric is several times noisier than the model.}
Before quantization, replicate SD runs from 0.09 points
(MMLU/adam) to 0.32 (WG/adam), median 0.12: training
is close to reproducible (though it also moves the model little: condition means lie within
0.35 points of the untuned student, median 0.16; Appendix~\ref{app:floor}),
and a $0.5$-point improvement is a
$1.6$--$5.8\sigma$ effect everywhere. The pipeline does
not report that model. It reports the 4-bit one, and after quantization the SD
runs from 0.21 (HS/adam) to 0.89 points
(ARC-e/adam), median 0.55: 1.5--9.7$\times$
larger (median 3.8$\times$), in every one of the 16 conditions,
so the same proposal is a $2.4\sigma$ effect on HS/adam and
$0.56\sigma$ on ARC-e/adam. The extra noise is not training noise
scaled up: within a condition, a run's accuracy before and after quantization
barely correlate (pooled $r=+0.09$, from \ensuremath{-}0.32 to
+0.38), and the controls below trace it to the quantizer. A loop
that budgets replicates from the noise of the model it trains, rather than of
the artifact it scores, under-spends by roughly the square of that factor.

\paragraph{The effect is smaller than the instrument can resolve.}
The finding the pipeline exists to establish is the optimizer difference in
quantization loss (accuracy after GPTQ minus before, Muon against Adam). Over
all 480 runs it is not detected: pooled over tasks by inverse variance
it is $0.00\pm0.07$ points (95\%), and no task's
difference is significant (smallest Welch $p=0.06$, uncorrected).
Against a median replicate SD of 0.55 points on the same quantity,
the pooled effect is at most $0.13\sigma$, so $\rho\le0.13$ for it;
per task the 95\% bound reaches 0.67 points
($1.2\sigma$, WG), and the tasks do not detectably
disagree (Cochran's $Q=9.6$, $p=0.21$, a test with little power across
eight tasks), so there is no evidence that the pooled null hides opposite-sign effects. At $0.13\sigma$ a single-run
comparison is a coin flip. Measured against the pre-quantization SD instead (median
0.12), the pooled bound is $0.6\sigma$, still too small for one run to
resolve, so the conclusion would hold even if quantization added no noise.

\paragraph{Where the noise comes from.}
\label{sec:source}
Five controls, each a hypothesis whose test and implications we fixed before running
it, separate the sources (details, robustness checks and the two predictions that
failed are in Appendix~\ref{app:controls}). \textbf{Quantizer.} Quantizing the
trained models of each condition's first three replicates three more times each,
with the pipeline's own GPTQ call and identical inputs, gives a within-model SD of
0.15--1.15 points against 0.21--0.89
across 30 re-executions: pooled, the within-model variance is 1.13 times
the across-replicate variance (F interval 0.87--1.48), so
training differences account for little of the post-quantization noise.
\textbf{Calibration order.} The quantizer's randomness is its calibration order, which
the library draws at random on every call ($\S$\ref{sec:setup}): with that shuffle
off, three quantizations of the same model gave byte-identical weights in
16 of 16 models and 0.5\% of the within-model score variance with the shuffle on. Switching it off does not detectably change the variance a loop compares: quantizing all 30 replicates of ARC-e/adam, CQA/muon, HS/adam, WG/adam once each with the shuffle off gives 1.07 times the shuffled variance (an SD ratio of 1.04; F interval 0.75--1.55, paired bootstrap 0.62--1.92). Each model's weights become reproducible, but the error still differs between models.
\textbf{Search.} With every hyperparameter fixed and only the training seed varied,
the pre-quantization variance is 0.67 times the searched one
(0.40--1.18; SD ratio 0.82); since that also varies initialisation and data order,
a further control seeds only the search's sampler, so that replicates differ by GPU
nondeterminism (in training and evaluation) alone: 0.61 times (0.37--1.08), so
neither the search's draw nor GPU nondeterminism detectably dominates, except on HS/adam, where the search's draw is most of it
(0.09, 0.03--0.32; the smallest of four, but far below 0.5 and
singled out by both search controls, which share its denominator).

\paragraph{What best-of-one sees when nothing has changed.}
Take every ordered pair of replicates \emph{within} the same condition, over all
16 conditions at $n=30$; both came from identical code, so the
true effect is exactly zero. Across those 13920 pairs, an apparent improvement
of at least $0.5$ points occurs 1.8\% of the time before
quantization and 21.6\% after it, where a full point appears
9.2\% of the time and the $95$th percentile of the spurious gain
is 1.31 points. On our runs, that covers 6 of the 8 gains
claimed in $\S$\ref{sec:wild} (0.3--2.4 points); only the
2 largest exceed it, and 0.5\% of null pairs still reach the largest;
a maximum of five against one run, as there, is more permissive still.

\subsection{The optimized proxy does not track the reported metric}
\label{sec:proxy}

A loop accepts on whatever is cheap. Here that is validation loss; what gets
reported is benchmark accuracy. If the proxy worked, lower loss would go with
higher accuracy: a \emph{negative} correlation. Because Adam and Muon sit on
different loss scales, we standardise both quantities within each (task,
optimizer) condition and pool: $r=+0.08$ over 480 runs,
permutation $p=0.11$ (shuffling accuracy within each of the 16
conditions), and $r=\ensuremath{-}0.03$ against post-quantization
accuracy. Pooling hides a split rather than a null (Table~\ref{tab:proxy}): the
correlation runs from \ensuremath{-}0.64 on MMLU to +0.62 on
HS, significantly the wrong way on 2 tasks and the right
way on 1 after Holm correction. The searched distillation weight is
not the explanation: validation loss rises with $\lambda$
($r=+0.47$ within condition), so a search that minimises it is pushed
toward $\lambda=0$, but partialling $\lambda$ out leaves the split intact
(\ensuremath{-}0.64 to +0.62; 2 tasks significantly the
wrong way and 2 the right way), and so does keeping only the
219 replicates with $\lambda=0$, whose validation loss is plain cross-entropy
(pooled $r=\ensuremath{-}0.01$; HS +0.81, MMLU \ensuremath{-}0.57). Stated as the decision a loop makes,
keeping the replicate with the lowest validation loss, the chosen replicate's
median accuracy rank is 19.5 of 30 (rank 1 best, ties counted
in its favour), at the upper edge of the central 95\% range a random pick ranked the
same way would give ($[7.5, 19.5]$; $p=0.03$ for worse than
chance, a direction we did not fix in advance): no better than chance, and if anything worse. A proxy whose
sign depends on the task cannot carry an accept decision, and on the tasks where
the sign is significant, more replicates would not reverse it.

\begin{table}[t]
\centering\small
\caption{\textbf{The validation loss the search minimises does not predict
benchmark accuracy, and its sign depends on the task.} Pearson $r$ between
best-trial validation loss and pre-quantization accuracy, both standardised
within (task, optimizer) condition, $n=30\times2$ per task; $r_{|\lambda}$
partials out the searched distillation weight $\lambda$; $p$ is Holm-adjusted over the
8 tasks (for $r$; the partial counts in the text use the same correction). A working proxy would give negative $r$.}
\label{tab:proxy}
\begin{tabular}{l*{8}{r}}
\toprule
& ARC-e & CQA & HS & MMLU & OBQA & PIQA & SIQA & WG \\
\midrule
$r$ & $+0.46$ & $-0.11$ & $+0.62$ & $-0.64$ & $+0.25$ & $-0.01$ & $-0.25$ & $+0.27$ \\
$r_{|\lambda}$ & $+0.37$ & $-0.05$ & $+0.62$ & $-0.64$ & $+0.14$ & $-0.19$ & $-0.38$ & $+0.23$ \\
$p_{\text{Holm}}$ & 0.001 & 0.832 & $<$0.001 & $<$0.001 & 0.208 & 0.958 & 0.208 & 0.195 \\
\bottomrule
\end{tabular}
\end{table}

\section{Accept rules}
\label{sec:rules}

We race candidate accept rules by resampling the real runs. Pools are the
16 conditions at $n=30$ of Figure~\ref{fig:floor}. The
incumbent is 5 runs drawn from a condition's pool; a candidate is drawn
from the same pool (a true null) or from that pool shifted by $\Delta$ times the
condition's own SD $\sigma$ (a true effect), and may use up to 8 runs.
Draws are with replacement, so incumbent and candidate can share runs. A valid
rule accepts at most $\alpha=0.05$ under the null. Each cell is 60,000
replays, a condition drawn at random each time (Monte Carlo SE $\approx0.002$), with
$\sigma$ known; $\S$\ref{sec:sigma} drops that. Because effects are measured in
each pool's own $\sigma$, the race tests the rules on real, discrete, skewed
data rather than on the size of the floor: run on the post-quantization pools,
every rate in Table~\ref{tab:rules} moves by at most a few points
(best-of-one 48.7\%, Welch 4.5\%, peeking
11.4\%, information-clock e-process 0.2\%).

\begin{table}[t]
\centering\small
\caption{\textbf{Rules that decide on one run have no error control; a
plug-in e-process lacks it too; on the information clock it is valid but nearly
powerless at this horizon.} False-accept rate under a true null and power at
two effect sizes $\Delta$, replaying real pre-quantization runs,
$\alpha=0.05$, oracle $\sigma$ for the rules that use one (Welch estimates its own), 60,000 replays per cell. ``Runs'' is
candidate executions consumed; Runs$^{0.5\sigma}$ is the same at
$\Delta=0.5\sigma$.}
\label{tab:rules}
\begin{tabular}{lrrrrr}
\toprule
& \multicolumn{2}{c}{Null ($\Delta=0$)} & \multicolumn{3}{c}{True effect} \\
\cmidrule(lr){2-3}\cmidrule(lr){4-6}
Accept rule & False acc. & Runs & pw@$0.5\sigma$ & pw@$1\sigma$ & Runs$^{0.5\sigma}$ \\
\midrule
best-of-1 (one run vs.\ incumbent mean) & 0.458 & 1.0 & 0.672 & 0.833 & 1.0 \\
fixed-sample Welch~\citep{welch1947generalization}, $k{=}5$ & 0.046 & 5.0 & 0.180 & 0.422 & 5.0 \\
naive sequential peeking & 0.114 & 3.2 & 0.319 & 0.594 & 4.0 \\
e-process, plug-in incumbent mean & 0.038 & 7.9 & 0.181 & 0.487 & 7.5 \\
e-process, information clock & 0.002 & 8.0 & 0.019 & 0.108 & 7.9 \\
\bottomrule
\end{tabular}
\end{table}

Two readings. First, the shipped default accepts 45.8\% of worthless
changes, close to the one half symmetry gives any noisy metric; its apparent power advantage (0.67 at $0.5\sigma$ against
0.18 for Welch) is not power at all, since a rule that accepts nearly half
of everything will of course accept most true effects. Second, running a
one-sided Welch test after every run from the second, accepting at $p<\alpha$ and
giving up at $p>0.40$, inflates the false-accept rate to 11.4\%, more
than double its nominal 5\%. That is exactly
what an engineer writes to save GPU time, and it fails for the classical reason:
the loop gets many chances to cross a threshold on noise alone.

\paragraph{A plug-in e-process is not anytime-valid.}
The natural gate applies Robbins' normal mixture~\citep{robbins1970lil} over
$S_t=\sum_{i\le t}(x_i-\bar y_m)/\sigma$, the candidate's runs against the
incumbent's $m=5$-run mean, as if that mean were known. It is not: its
error is shared by every term, so the variance of $S_t$ grows as $t+t^2/m$ rather
than $t$, and the mixture under-covers more the longer the loop runs. Its
false-accept rate is 3.8\% at our horizon of 8 runs, which
looks valid, but 14.9\% at 32 and 28.0\% at 128, tending
to $1/2$ (for large $t$, $S_t/t$ converges to minus the incumbent's error, which is
positive half the time, and the mixture then crosses its threshold). An
autonomous loop that runs long is exactly the case it fails. The fix runs the
same mixture, with scale $\tau=1$ and acceptance only for $B_t>0$, on the
information clock $I_t=tm/(m+t)$ with $B_t=S_t\,m/(m+t)$,
\[
E_t \;=\; \frac{1}{\sqrt{1+I_t\tau^2}}
          \exp\!\left(\frac{\tau^2 B_t^2}{2\,(1+I_t\tau^2)}\right),
\]
under which the score is Brownian motion in $I_t$, $E_t$ is a nonnegative
martingale with $\mathbb{E}[E_t]=1$ under the null, and Ville's
inequality~\citep{ville1939collectif} gives
$\Pr(\exists t:\, E_t \ge 1/\alpha)\le\alpha$ at every horizon: false-accept
0.2\%, 0.3\% and 0.4\% at 8, 32 and 128
runs. Since $I_t<m$, its evidence is capped by the incumbent's own runs, a cap
any test against a fixed incumbent shares.

\paragraph{The guarantee is expensive.}
The valid gate holds $\alpha$ with room to spare and has little power left:
0.019 at $0.5\sigma$ after 7.9 candidate runs, against
0.180 for a fixed-sample Welch test on five. At $0.5\sigma$ its power is below
$\alpha$ itself, below even a test that ignores the data and accepts with probability $\alpha$, and at $1\sigma$ Welch needs only 3 runs per arm to match the power the gate
reaches (0.11) in 7.7. The two-sided
mixture spends part of $\alpha$ on the wrong direction, but the best one-sided
half-normal mixture we tried ($\tau\in\{0.5,1,2,4\}$; best $\tau=2$) still
reaches only 0.058 at $0.5\sigma$, false-accept 0.9\%. This is
the price of this mixture at this horizon and incumbent size. A loop that knows its horizon
should not pay it and should gate with a fixed-sample test; the e-process earns
its place only when the stopping time genuinely cannot be fixed in advance, and
then the loop should expect it to confirm only large effects.

\subsection{Validity is bought with a measured $\sigma$}
\label{sec:sigma}

The e-process standardises by $\sigma$, and where $\sigma$ comes from is not a
detail. We resample the gate's inputs from the real runs of all 16
conditions at $n=30$, 200,000 null replays per condition and source,
and count a condition as inflated when its false-accept rate exceeds $\alpha$ at
a Bonferroni-corrected one-sided 5\% level (16 conditions per source). An oracle
$\sigma$ gives 0.18\% on average. On a discrete metric a small
calibration often returns $\hat\sigma=0$ (all runs tied: 13\% of
five-run draws on OBQA/adam), and a gate that divides by it accepts almost
anything, so we floor $\hat\sigma$ at one test item; making no decision on a tied
draw instead gives the same counts. Estimating $\sigma$ from three calibration
runs then inflates the rate in 11 of 16 conditions, because an
unluckily small $\hat\sigma$ inflates every $z$-score, and four runs in
7; reusing the incumbent's own five runs, the shortcut a loop would reach
for, inflates it in 5 (worst 9.2\%). The smallest budget
with no detectable inflation, at it and at every larger budget tested (3--10 and
20 runs), is 9 runs (mean
1.7\%, worst 4.9\%, ARC-e/muon, with no margin to spare); below it,
5 runs inflate 3 conditions, and 6, 7 and 8 runs one each (worst ARC-e/muon). Calibration runs are drawn with replacement, as fresh
runs would be (from a 30-run pool this shrinks $\mathbb{E}\hat\sigma^2$ by $29/30$, erring
slightly towards more inflation); drawing them without replacement understates it. The plug-in gate needs far more
and still fails: at 10 runs it is inflated in 14 conditions, and at 20 in
9. On the post-quantization pools the same gate shows no detectable
inflation from 8 runs (three runs inflate 16 conditions,
five runs 6).

\paragraph{Five runs cannot describe the floor.}
Taking each condition's first five replicates, the five-run SD lands between
0.48 and 1.52 times the $n=30$ value. That
is what sampling alone predicts: for Gaussian runs, 95\% of five-run SDs fall
between 0.35 and 1.67 times the true value. A loop that sizes
its $\sigma$ from five runs can be low by a factor of nearly three, which is
why Figure~\ref{fig:floor} is measured at $n=30$.

\section{The same failure in a claim of our own}
\label{sec:wild}

The pipeline studied here is our own, described in an earlier preprint of ours~\citep{sander2026advancing}. In that preprint both arms' final training used the same optimizer, so its arms differ in search configuration rather than in optimizer; the point below concerns how its runs are summarised and does not depend on that. We use it as a worked example because the
failure this paper is about (an accept decision driven by the wrong summary
statistic) appears there in a concrete, checkable form: its headline accuracy
claim fails when the same runs are summarised by their mean instead of their
maximum.

Its headline claim is that the maximum accuracy achieved by the pipeline exceeds
the pretrained GPTQ baseline across all eight benchmarks, with gains of
0.3--2.4 points, ``an improvement of the same order
of magnitude as the total quantization-induced accuracy decay.'' That comparison
takes the \emph{maximum} over five search replicates and sets it against a
single baseline run. The maximum column has a traceable origin: a reviewer of an
earlier submission asked for multi-seed results and confidence intervals, and
the revision answered with five replicates per condition, reported as mean,
standard deviation and the maximum over replicates. Table~\ref{tab:selection}
recomputes the claim from both columns.

\begin{table}[t]
\centering\small
\caption{\textbf{The same runs, summarised two ways: the claim depends on
the summary statistic.} Baseline is a single run; the pipeline
columns are the mean and the maximum over the same five replicates, each taken
from the better of the manuscript's two arms, labelled Adam and Muon (a second selection,
which flatters the mean column too). On maxima the claim holds on
8/8 tasks (+0.97 points on average); on means,
3/8 (\ensuremath{-}0.70). The gap between the two (the selection bias
of a best-of-five) is 0.73 points over the 7
tasks other than MMLU, comparable to the claimed effect, and 1.67 with
MMLU's collapsed replicates included.}
\label{tab:selection}
\begin{tabular}{lrrrrr}
\toprule
Task & Baseline ($n{=}1$) & Pipeline mean & Pipeline max & mean $-$ base & max $-$ base \\
\midrule
ARC-e & 69.32 & 70.04 & 70.71 & $+0.72$ & $+1.39$ \\
CQA & 72.65 & 72.65 & 73.14 & $+0.00$ & $+0.49$ \\
HS & 70.64 & 70.37 & 70.95 & $-0.27$ & $+0.31$ \\
MMLU & 57.87 & 50.59 & 58.86 & $-7.28$ & $+0.99$ \\
OBQA & 38.00 & 39.16 & 40.40 & $+1.16$ & $+2.40$ \\
PIQA & 76.22 & 76.40 & 77.04 & $+0.18$ & $+0.82$ \\
SIQA & 47.65 & 47.52 & 48.11 & $-0.13$ & $+0.46$ \\
WG & 67.48 & 67.47 & 68.35 & $-0.01$ & $+0.87$ \\
\bottomrule
\end{tabular}
\end{table}

No data was withheld: the per-replicate means appear in the same table
as the maxima, and the claim simply reads off the wrong column. Every number in
Table~\ref{tab:selection} is the manuscript's own published figure, so the
arithmetic does not depend on our re-execution. Its MMLU mean is pulled far
below its maximum by replicates that collapsed, which is why the caption also
gives the bias without MMLU. Outside MMLU the mean gain is
+0.24 points (3 tasks up, 1 level, 3
down), and the 0.73-point gap between maximum and mean is about what
selection alone would produce: the maximum of five Gaussian draws exceeds their mean by
$1.16\sigma$, more when the better arm is also chosen, or 0.64
points at the median post-quantization SD of our runs. Its baseline is itself one quantization draw, and on our runs one draw of a fixed model has a median SD of 0.48 points (Appendix~\ref{app:controls}).

The point is not that anyone was careless. Reading the wrong column is precisely
the decision an autonomous loop makes when it accepts on the best of a few runs,
and it makes that decision automatically, around a hundred times a night, with no
table to read across.

\section{Recommendations}

\begin{enumerate}[leftmargin=*,itemsep=1pt,topsep=2pt,parsep=0pt]
\item \textbf{Re-execute before you search, and measure the artifact you
      score.} Run one fixed configuration enough times to see the floor of the
      metric the loop will compare, after every post-processing step: here the
      quantized model is 3.8$\times$ noisier than the trained one
      (median), and since replicates scale with $\sigma^2$, a budget set from the
      trained model is about 15$\times$ too small. A fixed calibration order did not detectably change the variance between models. Re-quantizing one model varies about as much as re-executing the pipeline, so scoring each candidate as the mean of several quantizations, shuffle on, should shrink the floor a loop compares (inferred, not measured); the shipped model is still one draw. If the
      gate needs $\sigma$, 9 runs (8 on the post-quantization metric) of calibration showed no detectable
      inflation in any of the 16 conditions; five broke it in 3 before
      quantization and in 6 after ($\S$\ref{sec:sigma}).
\item \textbf{Choose where to search using that floor.} On the reported metric
      the same $0.5$-point target is $2.4\sigma$ on
      HS/adam and $0.56\sigma$ on ARC-e/adam. Searching on the
      second spends GPU-hours to sample noise; raise the target, raise the
      budget, or pick a different benchmark.
\item \textbf{Gate with a test whose guarantee matches how the loop stops.}
      If the loop can fix its horizon, use a fixed-sample test: a five-run
      Welch test holds $\alpha$ (4.6\%) with far more power than the
      anytime-valid gates we tried at that horizon (Table~\ref{tab:rules}). Never peek at
      a fixed-sample test. If the stopping time cannot be fixed, use an
      e-process on the information clock, not the plug-in one, and expect it to
      confirm only large effects.
\item \textbf{Never gate on a proxy you have not correlated with the reported
      metric.} Here its sign depends on the task ($\S$\ref{sec:proxy}), and on the
      tasks where it is significant, more replicates would not reverse it.
\item \textbf{Report the statistic you gated on.} If a loop accepts on maxima,
      its log must report maxima for the incumbent too. Asymmetric summarisation
      is where the claim of $\S$\ref{sec:wild} came from.
\end{enumerate}

\section{Limitations}

One pipeline, one model family, one student scale (3B), one quantization method,
one GPU type, one frozen synthetic dataset and 8 benchmarks: the mechanism does not depend on the value of the noise
floor, but the numbers in Figure~\ref{fig:floor} should not be transplanted. Our
30 replicates per condition bound each condition's SD within the bootstrap
intervals of Table~\ref{tab:floor-ci} (up to $2.9\times$ wide, ARC-e/muon, before quantization), but one pipeline cannot establish what
the floor will be for another, and in particular how much noise a different
quantizer adds; \texttt{autoresearch} motivates the question, but we did not measure its
$\sigma$. Our $\rho$ is measured for the one proposal this pipeline was built to test, which turned out null; the effects an agent proposes elsewhere may
be larger. Here fine-tuning moves accuracy little, so the floor is that of a
pipeline whose training changes the model modestly. The decomposition controls of $\S$\ref{sec:source} use three models $\times$ four quantizations and one model $\times$ three unshuffled ones per condition, four conditions $\times$ 30 unshuffled ones, and four conditions $\times$ ten runs per arm, each at one configuration per condition: enough to rank the sources, not to estimate each precisely. The accept-rule race treats proposals as
independent, which a real agent's are not: an agent conditioning
each proposal on the accepted history faces a compounding error problem that
per-decision control does not solve, and composing our gate with online FDR over
the stream~\citep{sargsyan2025rigor} is the obvious next step. The e-process
assumes an approximately Gaussian standardised increment; the replay in
Table~\ref{tab:rules} uses real, discrete runs and the gate still holds
$\alpha$ with $\sigma$ known or estimated from 9 or more runs, but that
is evidence, not a guarantee.

\begin{ack}
We thank Jacob Sander, who built the original pipeline, for its manifests and
for consenting to the re-analysis in Section~\ref{sec:wild}. This work was supported by the DEVCOM
Army Research Laboratory under Cooperative Agreement No.~W911NF2420176.
\end{ack}

\bibliographystyle{plainnat}
\bibliography{refs}

\newpage
\appendix

\section{Pipeline details and per-condition noise floor at $n=30$}
\label{app:floor}

\paragraph{Pipeline.} Training data: about 600 synthetic instructions per task (1,643
for MMLU, its truncated set). Search space: $\lambda\in\{0,0.1,\dots,1\}$, LoRA rank
$8$--$64$ and scale $0.5$--$2$, learning rate $5\cdot10^{-6}$--$5\cdot10^{-4}$,
temperature $0.51$--$8.01$, weight decay $0$--$0.1$, scored by validation loss on a
held-out 10\%. Quantization: W4A16, 128 calibration rows from the task's own
synthetic set.

Figure~\ref{fig:floor} in the main text plots the per-condition standard
deviation before and after quantization. Table~\ref{tab:floor} gives the
underlying means and standard deviations, and Table~\ref{tab:floor-ci} adds the
10k-bootstrap 95\% confidence interval on each standard deviation.

\begin{table}[h]
\centering\small
\caption{\textbf{The noise floor per condition, before and after
quantization.} Mean and SD of accuracy before (fp) and after (G) quantization
over 30 re-executions per condition, in accuracy points, beside the untuned
student (its GPTQ score is the mean of three quantizations; CQA, one).}
\label{tab:floor}
\setlength{\tabcolsep}{3.5pt}
\begin{tabular}{lrrrrrrrrrr}
\toprule
& \multicolumn{2}{c}{Untuned} & \multicolumn{4}{c}{Adam} & \multicolumn{4}{c}{Muon} \\
\cmidrule(lr){2-3}\cmidrule(lr){4-7}\cmidrule(lr){8-11}
Task & fp & G & Mean & SD & Mean$_\text{G}$ & SD$_\text{G}$ & Mean & SD & Mean$_\text{G}$ & SD$_\text{G}$ \\
\midrule
ARC-e & 71.00 & 69.25 & 71.04 & 0.092 & 69.47 & 0.894 & 71.08 & 0.106 & 69.54 & 0.622 \\
CQA & 73.71 & 71.66 & 73.83 & 0.129 & 71.84 & 0.748 & 73.78 & 0.243 & 71.79 & 0.694 \\
HS & 71.62 & 70.47 & 71.44 & 0.119 & 70.30 & 0.205 & 71.57 & 0.107 & 70.35 & 0.230 \\
MMLU & 62.28 & 59.42 & 62.36 & 0.086 & 59.45 & 0.464 & 62.34 & 0.095 & 59.46 & 0.440 \\
OBQA & 39.40 & 39.20 & 39.05 & 0.104 & 38.37 & 0.743 & 39.20 & 0.174 & 38.69 & 0.662 \\
PIQA & 76.82 & 76.50 & 77.03 & 0.148 & 76.53 & 0.229 & 76.97 & 0.142 & 76.58 & 0.328 \\
SIQA & 47.44 & 47.65 & 47.20 & 0.114 & 47.17 & 0.489 & 47.19 & 0.132 & 47.30 & 0.512 \\
WG & 68.75 & 67.48 & 68.52 & 0.318 & 67.95 & 0.590 & 68.56 & 0.233 & 67.66 & 0.592 \\
\bottomrule
\end{tabular}
\end{table}

\begin{table}[h]
\centering\small
\caption{Replicate standard deviation per condition at $n=30$, before and
after quantization, with 10k-bootstrap 95\% CIs, sorted by the pre-quantization
SD.}
\label{tab:floor-ci}
\begin{tabular}{lrrlrl}
\toprule
Condition & $n$ & SD & 95\% CI & SD$_\text{GPTQ}$ & 95\% CI \\
\midrule
MMLU/adam & 30 & 0.086 & $[0.066,\,0.101]$ & 0.464 & $[0.341,\,0.560]$ \\
ARC-e/adam & 30 & 0.092 & $[0.069,\,0.112]$ & 0.894 & $[0.530,\,1.242]$ \\
MMLU/muon & 30 & 0.095 & $[0.068,\,0.119]$ & 0.440 & $[0.325,\,0.541]$ \\
OBQA/adam & 30 & 0.104 & $[0.076,\,0.125]$ & 0.743 & $[0.460,\,0.960]$ \\
ARC-e/muon & 30 & 0.106 & $[0.053,\,0.155]$ & 0.622 & $[0.451,\,0.753]$ \\
HS/muon & 30 & 0.107 & $[0.085,\,0.123]$ & 0.230 & $[0.182,\,0.266]$ \\
SIQA/adam & 30 & 0.114 & $[0.085,\,0.139]$ & 0.489 & $[0.357,\,0.594]$ \\
HS/adam & 30 & 0.119 & $[0.084,\,0.144]$ & 0.205 & $[0.139,\,0.265]$ \\
CQA/adam & 30 & 0.129 & $[0.097,\,0.152]$ & 0.748 & $[0.530,\,0.921]$ \\
SIQA/muon & 30 & 0.132 & $[0.094,\,0.163]$ & 0.512 & $[0.368,\,0.626]$ \\
PIQA/muon & 30 & 0.142 & $[0.103,\,0.176]$ & 0.328 & $[0.238,\,0.402]$ \\
PIQA/adam & 30 & 0.148 & $[0.096,\,0.197]$ & 0.229 & $[0.171,\,0.275]$ \\
OBQA/muon & 30 & 0.174 & $[0.129,\,0.213]$ & 0.662 & $[0.442,\,0.820]$ \\
WG/muon & 30 & 0.233 & $[0.168,\,0.285]$ & 0.592 & $[0.435,\,0.710]$ \\
CQA/muon & 30 & 0.243 & $[0.177,\,0.295]$ & 0.694 & $[0.481,\,0.834]$ \\
WG/adam & 30 & 0.318 & $[0.219,\,0.395]$ & 0.590 & $[0.386,\,0.764]$ \\
\bottomrule
\end{tabular}
\end{table}

\section{The noise-source controls in detail}
\label{app:controls}

For each control we fixed the hypothesis, the test and what each outcome would mean for
this paper before running it (the plan and results are released with the analysis); every run used the tree, data and harness of the main
campaign.

\paragraph{Quantizer (192 jobs).} The first three replicates of each condition,
each trained model quantized three more times on one GPU with the pipeline's own
call, plus the original quantization (two GPUs). The within-model SD has median
0.48 points; as we predicted, it is at least half the across-replicate SD in 16 of 16 conditions. The
pooled ratio 1.13 has F interval 0.87--1.48 and, bootstrapping
conditions (the F interval assumes equal variances across them),
0.86--1.37; a ratio above one is sampling error plus the two-GPU offset
below. Using only the
three one-GPU repeats gives 1.08 (0.80--1.50), leaving
training differences at most about 20\% of the post-quantization
variance. The original two-GPU quantizations sit +0.15 points above the
repeats (paired $t$ $p=0.14$, signed-rank $p=0.04$), a shift in the mean
that leaves spreads unchanged. \emph{One prediction failed:} re-scoring the
same quantized weights is not bit-exact; it reproduced the score in 21 of
48 cases and moved it by at most 7 questions.

\paragraph{Calibration order (48 + 120 jobs).} With
\texttt{shuffle\_calibration\_samples=False}, the condition's first replicate was quantized
three times: weights byte-identical in 16 of 16 models (a weight-hash check we added
after the runs) and 0.5\% of the within-model score variance with the shuffle on, below the 20\% threshold
we fixed in advance. \emph{A second prediction failed:} we expected the same score in at least
14 of 16 models and found it in 4 (at most 5 questions apart),
because scoring fixed weights is itself nondeterministic. All 30 replicates of
ARC-e/adam, CQA/muon, HS/adam, WG/adam were then quantized once each with the shuffle off: post-quantization variance
1.07 times the shuffled one (F interval 0.75--1.55; resampling replicates jointly, since the same
models are quantized both ways, 0.62--1.92), SD 0.15--0.82
points; per-condition ratios 0.55--1.38. The F interval's lower bound lies above one half; had a fixed order removed the quantization error, the ratio would fall towards the pre-quantization share (about 1/15). A fixed order instead freezes one error per model. A model's shuffle-off score barely predicts its shuffled one (within-condition $r=+0.12$, $p=0.19$), so a fixed order's error behaves like one fresh draw per model; the shuffle-off SD is still 2.8$\times$ the pre-quantization SD (median). The arms also differ in GPU count (one against two; the
quantizer control found a +0.15-point mean offset between them and no detectable effect on spreads:
its one-GPU-only ratio is 1.08). We read the result from the paired interval, which matches the design; the F interval gives the same reading.

\paragraph{Search (40 + 40 training runs).} In ARC-e/adam, CQA/muon, HS/adam, WG/adam, ten replicates each with every
hyperparameter fixed to one replicate's selected values and the training seed varied:
pre-quantization variance 0.67 times the searched one (0.40--1.18),
0.17 on HS/adam (0.07--0.61); post-quantization 0.89. Then ten
replicates with the full search and its sampler seeded identically (every condition's ten
replicates selected identical hyperparameters): pre-quantization 0.61
(0.37--1.08), per condition 0.62--0.71 in three
conditions (each interval includes 0.5) and 0.09 (0.03--0.32) on
HS/adam; post-quantization 0.93 (0.57--1.66), as the
quantizer control predicts. Its residual also contains evaluation noise.

\end{document}